\documentclass[10pt,logo]{dobottechreport}
\usepackage[authoryear,round,semicolon]{natbib}
\usepackage{array,multirow,placeins,titletoc,wrapfig}
\IfFileExists{t1lmtt.fd}{}{}
\IfFileExists{t1lmss.fd}{}{}

\newcommand{\arise}{\textbf{\textcolor{dobotblue}{ARISE}}}
\definecolor{dobotteal}{HTML}{8F6A00}
\hypersetup{linkcolor=dobotteal,citecolor=dobotteal}
\titleformat{\section}{\large\bfseries\headingfont}{\color{dobotblue}\thesection}{0.5em}{\color{dobotblue}#1}
\titleformat{name=\section,numberless}{\Large\bfseries\headingfont}{}{0pt}{\color{dobotblue}#1}
\titleformat{\subsection}{\large\bfseries}{\color{dobotblue}\thesubsection}{0.5em}{\color{dobotblue}#1}
\titleformat{\subsubsection}{\bfseries}{\color{dobotblue}\thesubsubsection}{0.5em}{\color{dobotblue}#1}
\makeatletter
\def\fps@figure{!t}
\def\fps@table{!t}
\makeatother
\makeatletter
\usepackage{etoolbox}
\patchcmd{\maketitle}{{\raggedright \titlefont \@title\par}}{{\centering \titlefont \@title\par}}{}{}
\makeatother
\title{ARISE: Understanding Failure Modes and Improving the Performance of RLT in Practice}
\author{\centering%
  \textbf{Junyu Lu}\textsuperscript{1,*}\enspace
  \textbf{Jinwei Liu}\textsuperscript{1,*}\enspace
  \textbf{Shichao Weng}\textsuperscript{1,*}\enspace
  \textbf{Yuhua Zhou}\textsuperscript{2}\enspace
  \textbf{Cheng Qian}\textsuperscript{1}\enspace
  \textbf{Haojie Luo}\textsuperscript{1}\enspace
  \textbf{Wantong Zhang}\textsuperscript{1}\authorcr\vspace{2.5pt}
  \textbf{Zhiqiang~Wang}\textsuperscript{1}\enspace
  \textbf{Zixuan Feng}\textsuperscript{1}\enspace
  \textbf{Rongfeng Wang}\textsuperscript{1}\enspace
  \textbf{Chuan Xiao}\textsuperscript{3}\enspace
  \textbf{Shuyuan Zheng}\textsuperscript{3}\authorcr\vspace{2.5pt}
  \textbf{Jinwei Du}\textsuperscript{4,\dag}\enspace
  \textbf{Tiancheng Feng}\textsuperscript{1,\dag}\enspace
  \textbf{Guanwu Li}\textsuperscript{1,\ddag}\\\vspace{4pt}
  {\normalfont\Affilfont \textsuperscript{1}Dobot Robotics\quad
   \textsuperscript{2}Zhejiang University\quad
   \textsuperscript{3}Osaka University\quad
   \textsuperscript{4}Independent Researcher\par}
  \vspace{4pt}
  {\normalfont\Affilfont \textit{First-author contact:}
   \href{mailto:jun_yu_lu@163.com}{jun\_yu\_lu@163.com}}
}
\equalcontribution{Equal contribution.}
\projectleader{Project leaders.}
\correspondingauthor{Guanwu Li (\href{mailto:lixi@dobot-robots.com}{lixi@dobot-robots.com})}
\hypersetup{pdfauthor={Junyu Lu, Jinwei Liu, Shichao Weng, Yuhua Zhou, Cheng Qian, Haojie Luo, Wantong Zhang, Zhiqiang Wang, Zixuan Feng, Rongfeng Wang, Chuan Xiao, Shuyuan Zheng, Jinwei Du, Tiancheng Feng, Guanwu Li}}

\newcommand{\projectpagelink}{\url{https://embodied-dobot.github.io/DOBOT-ARISE/}}
\newcommand{\githubrepolink}{\url{https://github.com/embodied-dobot/DOBOT-ARISE}}
\hypersetup{pdftitle={ARISE: Understanding Failure Modes and Improving the Performance of RLT in Practice},pdfsubject={ARISE precision-manipulation online reinforcement learning; working evidence draft},pdfkeywords={ARISE, RL Token, precision manipulation, residual reinforcement learning, vision-language-action models, reproducibility}}
\usepackage{trimclip}
\newcommand{\panelref}[2]{\hyperref[#1]{\autoref*{#1}(#2)}}
\begin{document}
\def\sectionautorefname{Section}
\def\subsectionautorefname{Section}
\def\subsubsectionautorefname{Section}
\def\appendixautorefname{Appendix}
\def\equationautorefname{Equation}
\maketitle
\begin{abstract}
Online reinforcement learning (RL) can improve the diverse manipulation capabilities of pretrained vision--language--action (VLA) models, especially in millimeter-level precision alignment, but directly fine-tuning the full model online is expensive and can erode pretrained competence. RL Token (RLT) sidesteps this cost: it keeps the VLA frozen and learns a small actor--critic over a compact token readout of its features, raising success rates and execution speed after only a few hours of online practice. However, these improvements do not always materialize in practice: in our experiments, the public RLInf implementation of RLT can fail to learn at all, exhibiting failure modes such as Critic hacking and failed capability inheritance. We analyze how each failure arises in controlled experiments and propose \textbf{\textcolor{dobotblue}{A}}nchored \textbf{\textcolor{dobotblue}{R}}esidual \textbf{\textcolor{dobotblue}{I}}mprovement from \textbf{\textcolor{dobotblue}{S}}uccessful \textbf{\textcolor{dobotblue}{E}}xperience (\arise{}), a training recipe that prevents these failures and improves beyond RLInf-RLT. \arise{} comprises five techniques---Split-Path Clipping, Critic LayerNorm, a Residual Actor, Success Anchors, and Chunk-Level gSDE. Across three precision-manipulation benchmarks, \arise{} consistently outperforms RLInf-RLT---on Letter Ensemble it reaches 78\% test success with 560 online episodes, fewer than half the 1,200 RLInf-RLT needs even with Critic LayerNorm (collapsing to 0\% without it), and on RoboDojo Build Tower it reaches 74\% success while RLInf-RLT's Actor remains at 0\% despite a 60\% frozen-VLA baseline.
\end{abstract}

\abscontent
\begin{center}
\includegraphics[width=.7\linewidth]{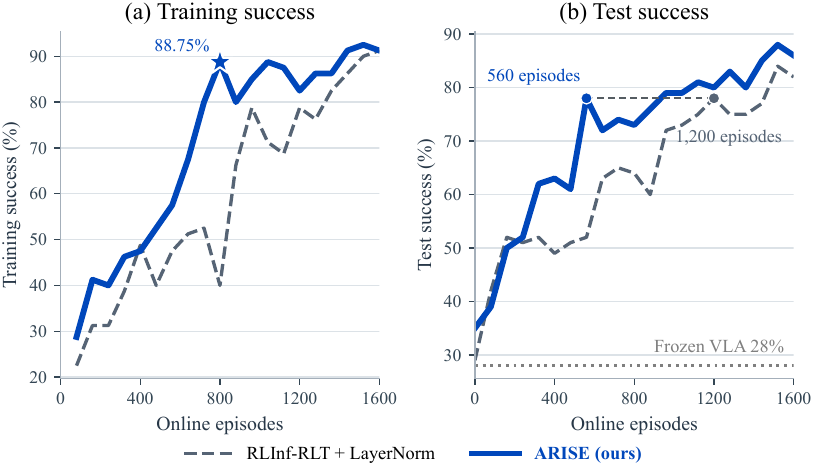}
\captionof{figure}{Training and test success on RoboFineMani@CoRL 2026's Letter Ensemble (critical phase). Training success is averaged over five rounds. The original RLInf implementation of RLT suffers from Critic hacking: its actor's success stays at 0\% after warm-up (\autoref{sec:critic-layernorm}), so we show the LayerNorm-stabilized variant here.}
\label{fig:t5-teaser}
\end{center}
\section{Introduction}
Pretrained vision--language--action (VLA) models~\citep{brohan2023rt2,kim2024openvla,intelligence2024pi0,intelligence2025pi05} perform a wide range of manipulation skills learned from large demonstration datasets. However, precision manipulation remains challenging: success often depends on millimeter-level alignment, where small errors at critical stages compound into complete failure. Because demonstrations cover these critical stages only imperfectly, a natural remedy is to let the policy improve from its own interaction experience~\citep{luo2024hilserl,lei2026rl100}. Directly fine-tuning the VLA is costly and risks destabilizing the pretrained model~\citep{intelligence2025recap,li2025simplevla,chen2025pirl}. RL Token (RLT)~\citep{xu2026rlt} avoids both: it freezes the VLA and trains lightweight Actor and Critic networks on a compact token representation of its features, improving both success rate and execution speed on millimeter-precision real-robot tasks within a few hours of online interaction.

However, these gains do not always materialize in practice. We apply the public RLInf implementation of RLT~\citep{yu2026rlinf} (RLInf-RLT) to new tasks in two control regimes: critical-phase manipulation (Letter Ensemble) and full-episode long-horizon manipulation (Build Tower). In our preliminary experiments, training collapses entirely: on both tasks the trained Actor's success falls to zero, even though the frozen VLA itself completes 28\% and 60\% of the test cases. A thorough analysis reveals that the naive RLT recipe suffers from several key issues, such as Critic hacking and failed capability inheritance. Understanding and preventing such failures is essential to realizing RLT's promise in practice.

To tackle this challenge, therefore, we analyze how each failure arises in controlled experiments. On Letter Ensemble, value estimates inflate to $2.18\times10^6$ during warm-up even though episode returns are bounded by $1$, and the Actor's success falls to zero (\autoref{fig:critic-layernorm-diagnostics}). To determine whether this stems from TD bootstrapping instability alone, we disable the Q term in the Actor objective while keeping the same Critic and warm-up data: value estimates then remain stable throughout warm-up, with mean Q at $0.07$. This control isolates the cause: Critic hacking comes from the Actor inflating value estimates in action regions where the Critic is never supervised, with TD bootstrapping further amplifying the inflation (\autoref{sec:critic-layernorm}). On Build Tower, inspecting round-0 command traces on 20 matched layouts reveals that the trained Actor never closes its right gripper and times out on every layout (\autoref{sec:residual-actor}): failed capability inheritance comes from requiring a lightweight MLP to reconstruct complete action chunks from compact features, where small reconstruction errors compound over long-horizon execution.

Guided by this understanding, we propose \textbf{\textcolor{dobotblue}{A}}nchored \textbf{\textcolor{dobotblue}{R}}esidual \textbf{\textcolor{dobotblue}{I}}mprovement from \textbf{\textcolor{dobotblue}{S}}uccessful \textbf{\textcolor{dobotblue}{E}}xperience (\arise), a training recipe that prevents these failures and improves beyond RLInf-RLT. \arise{} introduces five techniques. The first three are essential, as their omission can stall learning entirely in certain settings; the remaining two bring further improvements. Details are presented in \autoref{sec:fixed-full-method}.
\begin{enumerate}
  \item \textbf{Split-Path Clipping}, which always learns from legal actions and retains restoring gradients beyond the action bounds;
  \item \textbf{Critic LayerNorm}, which constrains hidden-layer activations and prevents Critic hacking;
  \item \textbf{Residual Actor}, which inherits the VLA's capability through a skip connection and refines it with bounded corrections learned by the MLP Actor;
  \item \textbf{Success Anchors}, which keep exploration near successful experience rather than always near the VLA reference;
  \item \textbf{Chunk-Level gSDE}, which explores smoothly via state-dependent chunk-level noise.
\end{enumerate}

Our contributions are summarized as follows. First, we identify and analyze two failure modes of the public RLT recipe on new tasks---Critic hacking and failed capability inheritance---through controlled experiments. Second, we propose \arise, a training recipe of five techniques that prevents these failures and improves beyond RLInf-RLT. Third, through progressive ablations on three precision-manipulation benchmarks, we quantify each technique's contribution: on Letter Ensemble, \arise{} raises success from the base VLA's 28\% to 78\% with only 560 online episodes---fewer than half the 1,200 episodes RLInf-RLT requires even with Critic LayerNorm; on Build Tower, it reaches 74\% where RLInf-RLT's Actor remains at 0\% despite a 60\% frozen-VLA baseline (\autoref{fig:t5-teaser}). Our implementation is based on RLInf-RLT~\citep{yu2026rlinf} and is open-sourced.

\section{Preliminaries}
\label{sec:preliminaries}
\subsection{Twin Delayed Deep Deterministic Policy Gradient (TD3)}

TD3~\citep{fujimoto2018td3} learns a deterministic actor $\mu_\theta$ and twin critics $Q_{\phi_1},Q_{\phi_2}$ from a replay buffer $\mathcal D$. With discount $\gamma$, termination indicator $d$, target parameters $(\bar\theta,\bar\phi_i)$, and feasible action set $\mathcal A$, both critics regress toward a shared clipped double-Q target with target policy smoothing:
\begin{align}
 \mathcal L_Q(\phi_i) &= \mathbb E_{(s,a,r,s',d)\sim\mathcal D,\,\epsilon}
      \big[(Q_{\phi_i}(s,a)-y)^2\big], \qquad i\in\{1,2\},\\
 y &= r+\gamma(1-d)\min_{j=1,2}Q_{\bar\phi_j}(s',a'),\\
 a' &= \operatorname{clip}_{\mathcal A}\big(\mu_{\bar\theta}(s')+\epsilon\big),\qquad
 \epsilon\sim\operatorname{clip}\big(\mathcal N(0,\tilde\sigma^2 I),-c,c\big).
\end{align}
During interaction, exploration noise is added to $\mu_\theta(s)$ before projecting to $\mathcal A$. On a delayed schedule (with Polyak rate $\tau$), TD3 updates the actor and target networks:
\begin{equation}
 \mathcal L_\mu(\theta)=-\mathbb E_{s\sim\mathcal D}\big[Q_{\phi_1}(s,\mu_\theta(s))\big],\qquad
 \bar\phi_i\leftarrow\tau\phi_i+(1-\tau)\bar\phi_i,\quad
 \bar\theta\leftarrow\tau\theta+(1-\tau)\bar\theta.
\end{equation}

\subsection{RL Token (RLT)}

Given observation $s$ and language instruction $\ell$, let $z_{1:M}=f(s,\ell;\theta_{\mathrm{vla}})$ denote the final-layer token embeddings of a pretrained VLA, and let $\bar z_i=\operatorname{sg}(z_i)$ denote stop-gradient targets. RLT~\citep{xu2026rlt} appends a learned token $e_{\mathrm{rl}}$ and trains a lightweight encoder--decoder transformer $(g_\psi, d_\psi)$ with output projection $h_\psi$ via autoregressive reconstruction on demonstrations $\mathcal D_{\mathrm{demo}}$:
\begin{equation}
 z_{\mathrm{rl}} = g_\psi\bigl([z_{1:M},\,e_{\mathrm{rl}}]\bigr)_{M+1}, \qquad
 \mathcal L_{\mathrm{ro}}(\psi) = \mathbb E_{\mathcal D_{\mathrm{demo}}}\!\left[
 \sum_{i=1}^{M}\bigl\lVert h_\psi\bigl(d_\psi([z_{\mathrm{rl}},\,\bar z_{1:i-1}])\bigr)_i - \bar z_i\bigr\rVert_2^2\right].
\end{equation}
After representation training, $\theta_{\mathrm{vla}}$ and $\psi$ are frozen. At each decision step, the RL state combines the readout token with proprioception $s^p$ as $x=(z_{\mathrm{rl}}, s^p)$, and the VLA samples a reference action chunk $\tilde a\sim\pi_{\mathrm{vla}}(\cdot\mid s,\ell)$ of length $C$.

For a recorded chunk $a$ with $K\le C$ executed steps, rewards $r_{0:K-1}$, next state--reference pair $(x',\tilde a')$, and termination indicator $d$, the critic minimizes the chunked TD loss with $a'=\operatorname{clip}_{\mathcal A}(\mu_{\bar\theta}(x',\tilde a')+\epsilon)$:
\begin{align}
 \mathcal L_Q(\phi_i) &= \mathbb E_{(x,a,r_{0:K-1},x',\tilde a',d)\sim\mathcal D,\,\epsilon}\!
 \left[\bigl(Q_{\phi_i}(x,a)-\hat Q\bigr)^2\right], \qquad i\in\{1,2\}, \\
 \hat Q &= \sum_{j=0}^{K-1}\gamma^j r_j + \gamma^C(1-d)\min_{j=1,2}Q_{\bar\phi_j}(x',a').
\end{align}
Conditioned on $(x,\tilde a)$, the actor models a Gaussian chunk distribution, in the style of soft actor--critic~\citep{haarnoja2018sac}, and regularizes its output toward the VLA reference with weight $\beta$:
\begin{equation}
 \pi_\theta(a\mid x,\tilde a) = \mathcal N\bigl(\mu_\theta(x,\tilde a),\,\sigma^2 I\bigr), \qquad
 \mathcal L_\pi(\theta) = \mathbb E_{x,\tilde a\sim\mathcal D,\,a\sim\pi_\theta}\!\left[
 -Q_{\phi_1}(x,a) + \beta\lVert a-\tilde a\rVert_2^2\right].
\end{equation}
To prevent trivial copying of $\tilde a$, RLT applies reference action dropout during actor updates by randomly zeroing the input $\tilde a$; with human interventions, replay overwrites $\tilde a$ with the human action $a^{\mathrm{human}}$ on intervened chunks~\citep{xu2026rlt}.

\subsection{RLInf-RLT Baseline}

Our starting point is RLInf-RLT~\citep{yu2026rlinf}, the public RLInf implementation of RLT for autonomous simulation (without human interventions), using a Direct MLP Actor and unnormalized twin MLP Critics. During both rollouts and actor updates, RLInf-RLT samples $u_\theta\sim\mathcal N(\mu_\theta(x,\tilde a),\sigma^2 I)$ ($\sigma=0.1$ by default) and passes the \emph{clipped} chunk $a_\theta=\operatorname{clip}_{\mathcal A}(u_\theta)$ to both loss terms under scheduled weights $(w_Q,w_{\mathrm{BC}})$:
\begin{equation}
 \mathcal L_\pi^{\mathrm{RLInf}}(\theta) = \mathbb E_{x,\tilde a\sim\mathcal D,\,u_\theta}\!\left[
 -w_Q\min_{i=1,2}Q_{\phi_i}(x,a_\theta)
 +w_{\mathrm{BC}}\lVert a_\theta-\tilde a\rVert_2^2\right], \qquad
 a_\theta = \operatorname{clip}_{\mathcal A}(u_\theta).
\end{equation}
RLInf-RLT first warms up on VLA-collected transitions with small $w_Q$ and large $w_{\mathrm{BC}}$, then linearly ramps them toward online weights, retaining reference dropout in actor updates.

\providecommand{\arisehl}[1]{#1}
\renewcommand{\arisehl}[1]{{\color[RGB]{214,39,40}\boldsymbol{#1}}}

\section{ARISE}
\label{sec:fixed-full-method}
\begin{figure}[!t]
\centering
\includegraphics[width=\linewidth]{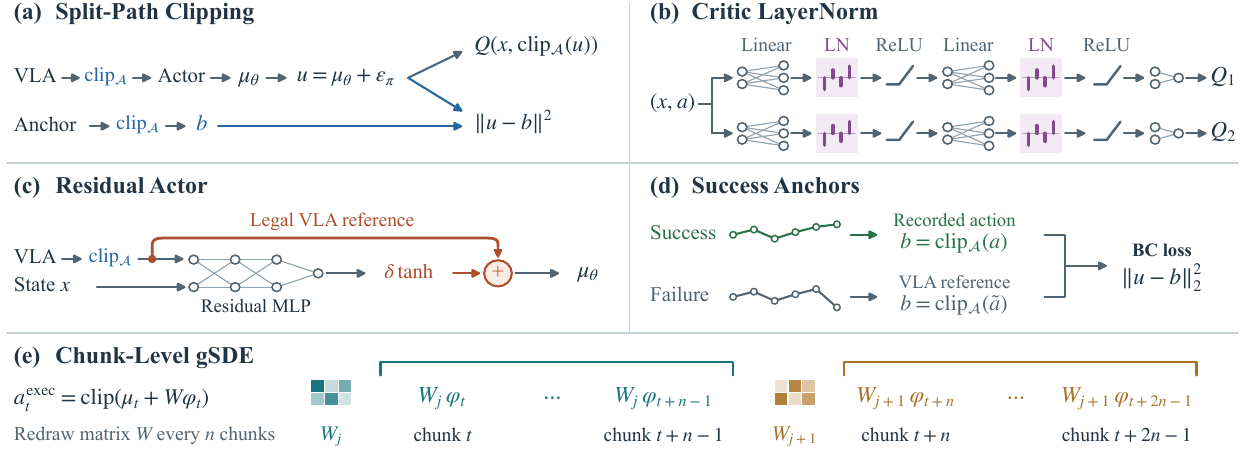}
\caption{The five techniques in ARISE. Panels (a) and (b) show how the Actor loss and the twin Critics use actions during training. Panels (c) and (d) show how the Actor refines a VLA action and how replay supplies its imitation target. Panel (e) shows rollout exploration with a noise matrix shared across $n$ consecutive action chunks before resampling.}
\label{fig:arise-method-overview}
\end{figure}

We propose \textbf{Anchored Residual Improvement from Successful Experience (\arise)} to address the practical failure modes of RLT during offline warm-up and online fine-tuning. Building on \autoref{sec:preliminaries}, \arise{} generates rollout actions via:
\begin{align}
 \mu_\theta(x,\tilde a) &= \operatorname{clip}_{\mathcal A}(\tilde a) + \delta\tanh f_\theta\bigl(x,\operatorname{clip}_{\mathcal A}(\tilde a)\bigr), \\
 a^{\mathrm{exec}} &= \operatorname{clip}_{\mathcal A}\Bigl(\mu_\theta(x,\tilde a) + W_\xi\varphi_\theta\bigl(x,\operatorname{clip}_{\mathcal A}(\tilde a)\bigr)\Bigr),
\end{align}
and updates the actor (with $u_\theta=\mu_\theta(x,\tilde a)+\epsilon_\pi$, $\epsilon_\pi\sim\mathcal N(0,\sigma^2 I)$) and LayerNorm-stabilized twin critics $Q_{\phi_i}^{\mathrm{LN}}$ ($i=1,2$) via:
\begin{align}
 \mathcal L_\pi^{\mathrm{ARISE}}(\theta) &= \mathbb E_{\mathcal D,\epsilon_\pi}\!\left[
 -w_Q\min_{i=1,2}Q_{\phi_i}^{\mathrm{LN}}\bigl(x,\operatorname{clip}_{\mathcal A}(u_\theta)\bigr)
 +w_{\mathrm{BC}}\bigl\lVert u_\theta - \operatorname{clip}_{\mathcal A}(a_{\mathrm{anchor}})\bigr\rVert_2^2\right], \\
 \mathcal L_Q^{\mathrm{ARISE}}(\phi_i) &= \mathbb E_{\mathcal D,\epsilon}\!\left[
 \bigl(Q_{\phi_i}^{\mathrm{LN}}(x,a)-\hat Q\bigr)^2\right],
\end{align}
where $a_{\mathrm{anchor}}$ uses recorded actions on successful episodes and the legal VLA reference otherwise, as detailed in \autoref{sec:success-anchors}. Throughout training, the actor's reference input is always the recorded VLA action $\operatorname{clip}_{\mathcal A}(\tilde a)$ stored in the replay buffer. Below, we detail the five key techniques in \arise{} (\autoref{fig:arise-method-overview}), highlighting each modification in bold red.

\subsection{Learning from Legal Actions: Split-Path Clipping}\label{sec:preclip-bc}
In the RLInf-RLT implementation~\citep{yu2026rlinf}, three improper action-bound clipping details can hinder actor learning. First, raw reference chunks $\tilde a$ sampled from a generative VLA can exceed the physical action bounds $\mathcal A$ (e.g., $[-1,1]$ in normalized joint coordinates), yet RLInf-RLT feeds unclipped $\tilde a$ directly into the actor, forcing the policy to learn from infeasible inputs. Second, the BC term anchors to the same unclipped $\tilde a$, which can pull an otherwise legal actor output past the boundary. Third, RLInf-RLT clips the input action $u_\theta$ for both the Q term and the BC term before computing the combined loss. Once the actor's output action is pushed outside $\mathcal A$---whether by an out-of-bounds anchor or a Q update---$\operatorname{clip}_{\mathcal A}(u_\theta)$ has zero derivative, cutting off gradients from both branches and leaving the coordinate trapped outside $\mathcal A$. Together, these issues make it difficult for the actor to learn legal corrections whenever the VLA proposes an out-of-bounds action.

\begin{figure}[!t]
\centering
\includegraphics[width=\linewidth]{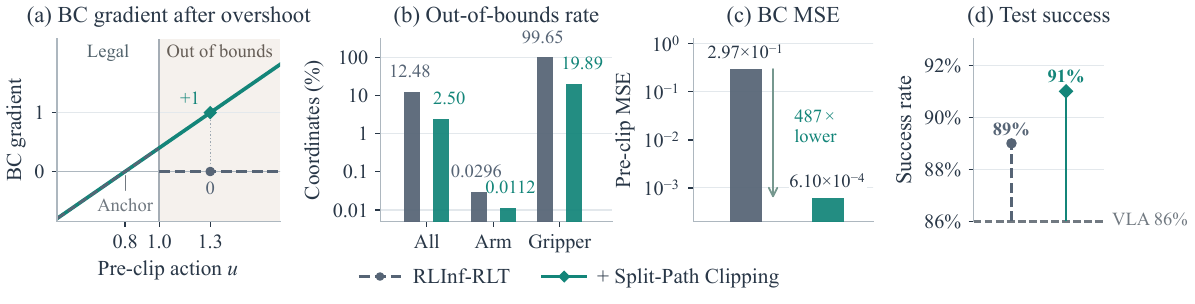}
\caption{Split-Path Clipping on ManiSkill Side Peg Insertion. (a) BC gradient for a scalar action with a legal anchor at $0.8$. Panels (b)--(d) compare RLInf-RLT and its Split-Path Clipping variant after warm-up. (b) Fraction of raw action coordinates outside the legal range. (c) Mean squared BC error before clipping. Panels (b) and (c) use logarithmic vertical axes. (d) Test success, with the frozen VLA at the dashed baseline.}
\label{fig:split-path-clipping}
\end{figure}

We propose \textbf{Split-Path Clipping} to address this problem. While storing legal executed actions $a=a^{\mathrm{exec}}\in\mathcal A$ in replay $\mathcal D$, we apply three modifications to action-bound clipping:
\begin{enumerate}
  \item \textbf{Clip VLA references before actor conditioning:} project $\tilde a$ to $\operatorname{clip}_{\mathcal A}(\tilde a)$ before passing it to the actor and residual skip.
  \item \textbf{Clip imitation anchors:} always project the BC target to $\operatorname{clip}_{\mathcal A}(a_{\mathrm{anchor}})$ so the actor is never pulled outside $\mathcal A$.
  \item \textbf{Split the Q and BC clipping paths:} retain $\operatorname{clip}_{\mathcal A}(u_\theta)$ in the Q branch so the critic evaluates only legal actions, while applying the BC loss directly to the pre-clipping output action $u_\theta$.
\end{enumerate}
Formally, this gives:
\begin{align}
 \mu_\theta(x,\tilde a) &= \arisehl{\operatorname{clip}_{\mathcal A}(\tilde a)} + \delta\tanh f_\theta\bigl(x,\arisehl{\operatorname{clip}_{\mathcal A}(\tilde a)}\bigr), \qquad
 u_\theta = \mu_\theta(x,\tilde a) + \epsilon_\pi, \\
 \mathcal L_\pi^{\mathrm{ARISE}}(\theta) &= \mathbb E_{\mathcal D,\epsilon_\pi}\!\left[
 -w_Q\min_{i=1,2}Q_{\phi_i}^{\mathrm{LN}}\bigl(x,\operatorname{clip}_{\mathcal A}(u_\theta)\bigr)
 +w_{\mathrm{BC}}\bigl\lVert \arisehl{u_\theta} - \arisehl{\operatorname{clip}_{\mathcal A}}(a_{\mathrm{anchor}})\bigr\rVert_2^2\right].
\end{align}
\panelref{fig:split-path-clipping}{a} illustrates the difference for a single action coordinate with upper bound $1$ and imitation target $0.8$. At $u=1.3$, clipping before computing the BC loss gives a gradient of zero. Computing the squared error on the raw output gives a gradient of $2(1.3-0.8)=1$, so gradient descent moves the output back toward the target.

On ManiSkill Side Peg Insertion~\citep{tao2025maniskill3}, the largest change after warm-up occurs at the gripper (\panelref{fig:split-path-clipping}{b}). With RLInf-RLT, $99.65\%$ of raw gripper coordinates exceed the action bounds, compared with $0.0296\%$ of arm coordinates. Split-Path Clipping reduces the gripper violation rate to $19.89\%$ and the overall rate from $12.48\%$ to $2.50\%$. The pre-clipping BC error falls by a factor of approximately $487$ (\panelref{fig:split-path-clipping}{c}). Test success rises from $89\%$ to $91\%$, compared with $86\%$ for the frozen VLA (\panelref{fig:split-path-clipping}{d}). \hyperref[app:split-path-protocol]{Appendix~\ref*{app:split-path-protocol}} describes the diagnostic protocol.

\subsection{Preventing Critic Hacking: Critic LayerNorm}
\label{sec:critic-layernorm}
\begin{figure}[!t]
\centering
\includegraphics[width=\linewidth]{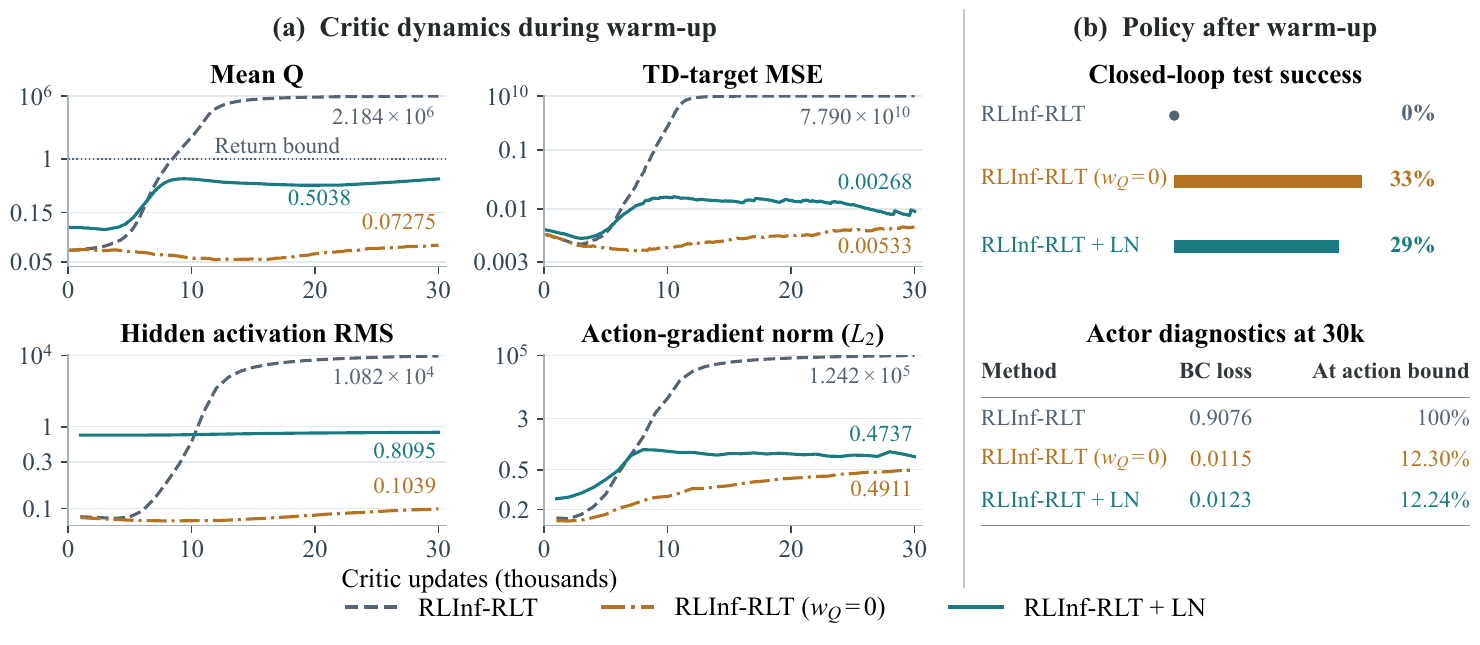}
\caption{Letter Ensemble Critic dynamics during warm-up (a) and post-warm-up test success and Actor diagnostics (b). Labels beside the smoothed curves give measurements at update 30,000.}
\label{fig:critic-layernorm-diagnostics}
\end{figure}

In our initial Letter Ensemble experiments with RLInf-RLT, offline warm-up on a fixed replay buffer suffered severe collapse: post-warm-up actor success fell to 0\%, all Actor action coordinates saturated at their bounds, and the critic's predicted Q-value rose sharply to $2.18\times10^6$ (\autoref{fig:critic-layernorm-diagnostics}).

Inspecting the warm-up curves reveals how this anomaly unfolds (\panelref{fig:critic-layernorm-diagnostics}{a}): even though episode returns are bounded by $1$, mean Q on a fixed training batch exceeded $1$ by update 6,400 and continued climbing across updates alongside a rising TD error.

To pinpoint whether this divergence stems from offline TD bootstrapping instability or from Critic hacking by the actor, we disable the Q term in the actor objective ($w_Q=0$) while keeping the default RLInf-RLT critic intact. Under $w_Q=0$, the default critic remains completely stable throughout warm-up (mean Q $0.07275$, TD MSE $0.00533$, and bound saturation $12.30\%$; \autoref{fig:critic-layernorm-diagnostics}). This rules out standalone TD bootstrapping divergence and confirms \emph{Critic hacking}: because the actor maximizes Q over its output actions while TD regression supervises the critic only at recorded replay actions, the actor continually pushes up Q-values in out-of-sample regions, and TD bootstrapping further amplifies these inflated Q estimates.

To see how Critic hacking disrupts actor learning, we examine the critic's internal representations across warm-up checkpoints (\panelref{fig:critic-layernorm-diagnostics}{a}). As Q inflates, the critic's hidden activations and action-gradient norm $\lVert\nabla_a Q\rVert$ grow during warm-up, causing the weighted Q term ($3.49\times10^5$) to overwhelm the BC term ($5.59$) by nearly five orders of magnitude and drive all Actor action coordinates to their bounds.

Because disabling $w_Q$ removes RL improvement, we instead follow normalization-based approaches to value stabilization~\citep{hussing2024highutd,ma2026dawn} and break this internal amplification by inserting \textbf{Critic LayerNorm} between each hidden linear layer and its ReLU in both critics:
\begin{equation}
 h_i^{(\ell)} = \operatorname{ReLU}\Bigl(\arisehl{\operatorname{LayerNorm}}\bigl(W_i^{(\ell)}h_i^{(\ell-1)} + c_i^{(\ell)}\bigr)\Bigr)
 \;\;\Longrightarrow\;\; \arisehl{Q_{\phi_i}^{\mathrm{LN}}}(x,a), \qquad i\in\{1,2\}.
\end{equation}
Repeating warm-up from identical initial linear weights on the same replay buffer (\hyperref[app:ln-protocol]{Appendix~\ref*{app:ln-protocol}}) kept mean Q below $1$ throughout all 30,000 updates ($0.5038$), stabilized hidden activations and action gradients (\panelref{fig:critic-layernorm-diagnostics}{a}), restored balance between the Q and BC terms ($0.081$ vs.\ $0.076$), and reduced bound saturation to 12.24\% (\autoref{fig:critic-layernorm-diagnostics}). Closed-loop Letter Ensemble success after warm-up rose from 0\% to 29\% (29/100 starts).

We therefore retain \textbf{Critic LayerNorm} in all subsequent experiments.

\FloatBarrier
\subsection{Refining Rather than Copying: Residual Actor}
\label{sec:residual-actor}

The original RLT algorithm requires a lightweight MLP Actor to reconstruct complete multi-step action chunks. On RoboDojo Build Tower, the pretrained VLA achieves 60\% test success. After warm-up, the Direct Actor (RLInf-RLT) achieves 0\% and the Residual Actor achieves 62\%. We inspect round-0 command traces on 20 matched layouts. The Direct Actor never closes its right gripper: its median minimum command is $0.632$, whereas the Residual Actor closes both grippers at $0.326$ and $0.327$. The Direct Actor times out at the 1,050-step limit on every layout; the Residual Actor completes $55\%$ of them.

Requiring a lightweight MLP to recover full VLA manipulation capability from scratch using compact features is both difficult and unnecessary. For long-horizon precision manipulation in particular, minor reconstruction errors in early steps compound across multi-step execution and become unrecoverable. Moreover, even on short-horizon tasks where initial performance is retained, spending the lightweight MLP's capacity simultaneously on ``action copying'' and ``action refinement'' slows down performance improvement.

Following residual control~\citep{johannink2018residual} and recent residual policies on frozen VLAs~\citep{yuan2025decorator,xiao2025pld}, we replace full-action prediction with a \textbf{Residual Actor}, allowing the network to learn only bounded action refinements on top of the legal reference $\operatorname{clip}_{\mathcal A}(\tilde a)$, while delegating action copying entirely to the skip connection:
\begin{equation}
\mu_\theta(x,\tilde a) = \arisehl{\operatorname{clip}_{\mathcal A}(\tilde a) + \delta\tanh f_\theta\bigl(x,\operatorname{clip}_{\mathcal A}(\tilde a)\bigr)}.
\end{equation}
We zero-initialize the output layer so the actor starts strictly equivalent to the pretrained VLA ($\mu_\theta(x,\tilde a) = \operatorname{clip}_{\mathcal A}(\tilde a)$). Because the network no longer needs to learn action copying, the reference action dropout originally designed to prevent the actor from trivially copying VLA actions is no longer necessary. The Residual Actor can observe the complete reference throughout and focus entirely on learning action refinements.

\begin{figure}[!t]
\centering
\includegraphics[width=\linewidth]{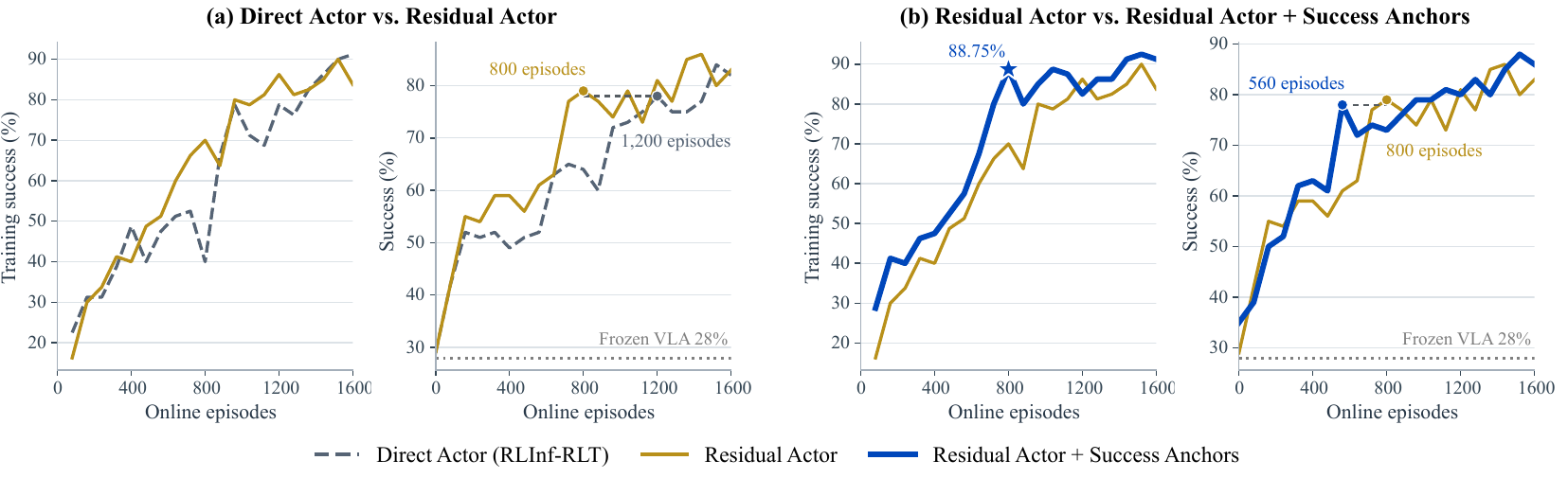}
\caption{Actor and anchor ablations on Letter Ensemble. Training success is averaged over five rounds. Test success is measured on 100 fixed starts, with the frozen VLA at 28\% (dotted line). Markers on the test curves indicate the first evaluation at or above 78\% for each method.}
\label{fig:t5-actor-anchor}
\end{figure}

On the critical-phase Letter Ensemble task starting from the same 29\% post-warm-up success rate, the Residual Actor converges substantially faster online: it reaches nearly 80\% success in only 800 online episodes (79\% at round 50), whereas the Direct Actor requires 1,200 episodes to achieve comparable performance (78\% at round 75), achieving an approximately $1.5\times$ speedup in sample efficiency (\panelref{fig:t5-actor-anchor}{a}). Over the full 100 rounds, this faster convergence also improves the overall test nAUC from 63.27\% to 68.65\% (+5.38 percentage points).

\FloatBarrier

\subsection{Keeping Exploration Near Successful Experience: Success Anchors}\label{sec:success-anchors}
RLT's BC regularizer~\citep{xu2026rlt,fujimoto2021td3bc} anchors the actor to expert actions on human-intervened trajectories~\citep{xu2026rlt,luo2024hilserl} and to the recorded VLA actions on the policy's own rollouts. This keeps the Actor improving within a local region centered on the VLA's actions, accelerating convergence.

However, centering on the VLA's actions is not always the best choice: some states call for larger corrections, and the VLA anchor pulls the policy back. A more direct alternative is to constrain the Actor to explore near successful trajectories. We therefore introduce \textbf{Success Anchors}, which choose the imitation target by the recorded episode outcome:
\begin{equation}
a_{\mathrm{anchor}}=
\begin{cases}
\arisehl{a}, & \text{if the episode succeeds},\\
\tilde a, & \text{otherwise},
\end{cases}
\end{equation}
using the recorded action chunk $a$ on successful episodes and the VLA reference $\tilde a$ otherwise. The target enters the BC loss through $\operatorname{clip}_{\mathcal A}(a_{\mathrm{anchor}})$ as in \autoref{sec:preclip-bc}; on episodes that terminate early, the choice is applied per step, and unexecuted trailing steps fall back to the VLA reference. In this way, successful corrections discovered online are consolidated into the policy, while failed attempts remain anchored to the VLA reference. As shown in \panelref{fig:t5-actor-anchor}{b}, this accelerates early online learning on Letter Ensemble: 78\% test success at round 35 with only 560 online episodes, compared to 61\% with a fixed VLA anchor, and a 100-round test nAUC of 70.78\% versus 68.65\%.

\FloatBarrier

\subsection{Exploring Smoothly across States: Chunk-Level gSDE}
\begin{figure}[!t]
\centering
\includegraphics[width=.9\linewidth]{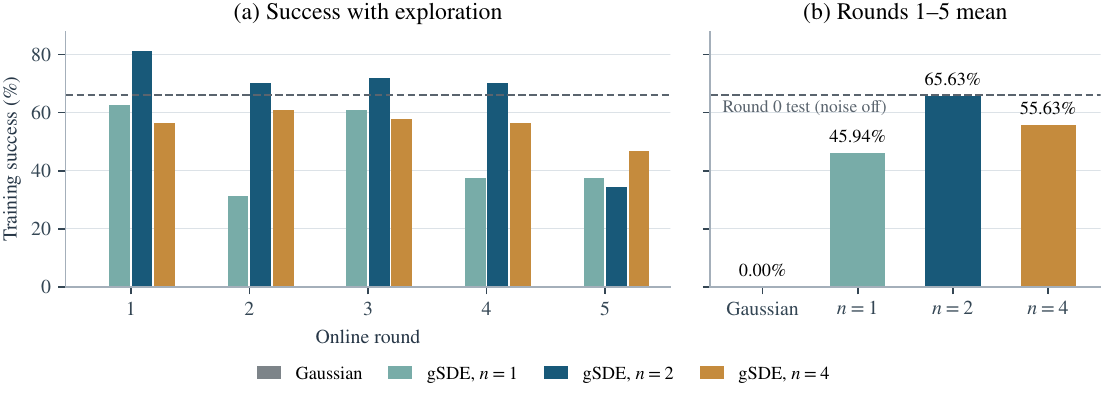}
\caption{Training success with exploration on RoboDojo Build Tower, by round (a) and averaged over rounds 1--5 (b). The dashed line marks the common round-0 test success with exploration disabled.}
\label{fig:tower-exploration}
\end{figure}

Online exploration must collect sufficient successful and failed trajectories, from which the Critic constructs its Q landscape and the action gradients that guide the Actor. On Build Tower, the round-0 checkpoint achieves 66\% test success with exploration disabled, compared with 60\% for the frozen VLA. With step-level independent Gaussian noise ($\sigma=0.1$), the same starting policy yields no successful training rollouts in round 1, and training success remains at zero through round 5 (\panelref{fig:tower-exploration}{a}).

Such noise is largely harmless for short critical-phase tasks: with only a few decisions left to execute, perturbations remain local, and the policy stays near its reference trajectory. Over a 1,050-step episode, however, the same per-step perturbations accumulate into substantial state drift, and small errors compound into complete task failure. Random sign reversals between consecutive draws add high-frequency jitter that breaks sustained contact---fatal for a task that must hold a grasp through transport and placement.

We therefore replace the step-level noise with state-dependent, chunk-level noise. In gSDE~\citep{raffin2022gsde}, a noise matrix is resampled periodically at the step level, and the perturbation magnitude is modulated by the policy's features, so the noise varies smoothly with the state. We move the resampling point from steps to the chunk grid: at the start of every $n$-th training chunk, we sample a noise matrix $W_\xi$ and execute
\begin{equation}
a^{\mathrm{exec}} = \operatorname{clip}_{\mathcal A}\Bigl(\mu_\theta(x,\tilde a) + \arisehl{W_\xi\varphi_\theta\bigl(x,\operatorname{clip}_{\mathcal A}(\tilde a)\bigr)}\Bigr),\qquad
W_{\xi,uv}\stackrel{\mathrm{i.i.d.}}{\sim}\mathcal N(0,\sigma_{\mathrm{matrix}}^2),
\end{equation}
sharing $W_\xi$ across the $n$ consecutive chunks before resampling it, so perturbations stay coherent across these chunks while retaining diversity over the longer horizon. Exploration is disabled at test evaluation ($W_\xi=0$), whereas actor updates retain $\epsilon_\pi$.

Starting from the same checkpoint, all three Chunk-Level gSDE variants ($\sigma_{\mathrm{matrix}}=0.1$) collect successful trajectories in every round (\panelref{fig:tower-exploration}{a}). Mean training success over the five rounds rises from 45.94\% at $n=1$ to 65.63\% at $n=2$, then falls to 55.63\% at $n=4$ (\panelref{fig:tower-exploration}{b}). We therefore use the two-chunk sharing window in \arise{}.

\section{Experiments}
\subsection{Tasks and Evaluation}
\label{sec:exp-setup}
We evaluate \arise{} against RLInf-RLT~\citep{yu2026rlinf} on three precision manipulation benchmarks spanning two control regimes (\autoref{tab:exp-tasks}). In the critical-phase regime, the policy takes over from qualified handoff states sampled by the base VLA: ManiSkill Side Peg Insertion~\citep{tao2025maniskill3} inserts a peg into a side-facing hole, and RoboFineMani@CoRL 2026's Letter Ensemble~\citep{xu2026metafine} inserts a letter-shaped piece into its matching slot under an 8\,mm tolerance. In the full-episode regime, the policy controls the robot from reset to completion: RoboDojo's Build Tower~\citep{chen2026robodojo} stacks blocks bimanually within a 1,050-step horizon. On ManiSkill Side Peg Insertion and Letter Ensemble, ordinary Gaussian noise already provides effective exploration, so \arise{} does not employ gSDE, and test success is measured on the same 100 fixed starts at each checkpoint; on Build Tower, \arise{} enables chunk-level gSDE noise, and policies run full episodes from reset on the same 50 fixed test layouts. All test evaluations disable exploration noise and run every five online rounds. We report checkpoint success rates and normalized area under the test success curve (nAUC). \autoref{app:protocols} provides the data splits, training budgets, and task-specific settings.

\begin{table}[!t]
\centering\small
\caption{Summary of evaluation benchmarks.}
\label{tab:exp-tasks}
\begin{tabular}{@{}llccc@{}}
\toprule
\textbf{Benchmark} & \textbf{Control regime} & \textbf{Frozen VLA} & \textbf{Fixed test bank} & \textbf{Online budget} \\
\midrule
ManiSkill Side Peg Insertion & Critical phase & $\pi_{0.5}$ BC5000 & 100 starts & 120 rounds (1,920 eps) \\
Letter Ensemble & Critical phase & $\pi_{0.5}$ fine-tuned & 100 starts & 100 rounds (1,600 eps) \\
RoboDojo Build Tower & Full episode & WALL-OSS-1.0-lite & 50 layouts & 20 rounds (1,280 eps) \\
\bottomrule
\end{tabular}
\end{table}

\subsection{Main Results}
\label{sec:main-results}
\autoref{tab:main-results} summarizes closed-loop test success across the three benchmarks.

\begin{table}[!t]
\centering\small
\caption{Closed-loop test success across the three benchmarks. Arrows span round 0 (post warm-up) to the best checkpoint (Peg: round 120; Letter Ensemble: round 100; Build Tower: round 15).}
\label{tab:main-results}
\begin{tabular}{@{}lccc@{}}
\toprule
\textbf{Method} & \textbf{Side Peg Insertion} & \textbf{Letter Ensemble} & \textbf{Build Tower} \\
\midrule
Frozen VLA & 86\% & 28\% & 60\% \\
RLInf-RLT & 89\% $\to$ 97\% & 0\% & 0\% \\
\arise{} & 92\% $\to$ 99\% & 35\% $\to$ 86\% & 66\% $\to$ 74\% \\
\bottomrule
\end{tabular}
\end{table}

On ManiSkill Side Peg Insertion (\texttt{PegInsertionSideWideClearance-v1} in ManiSkill3), RLInf-RLT's original benchmark, the frozen reference is a $\pi_{0.5}$-based VLA~\citep{intelligence2025pi05} trained with behavior cloning on the public \texttt{rlt-maniskill-PegInsertionSide-v1-400-succ} dataset for 5,000 steps, weighting each pre-handoff action step five times as heavily as each post-handoff step in the BC loss (74\% qualified handoff rate). Both methods train stably: RLInf-RLT reaches 89\% at round 0 and 97\% at round 120 against the VLA's 86\%, and \arise{} matches or exceeds it at every reported checkpoint (92\% at round 0, 99\% at round 120), confirming that its modifications do not degrade tasks where the baseline already works.

On Letter Ensemble, the frozen reference is a $\pi_{0.5}$-based VLA fine-tuned to an 86.5\% qualified handoff rate. The frozen VLA completes 28\% of the test starts, while naive RLInf-RLT collapses to 0\% after warm-up due to Critic hacking (\autoref{sec:critic-layernorm}); \arise{} starts at 35\% at round 0 and reaches 86\% at round 100. \autoref{sec:ablation} breaks down how each technique contributes to this recovery, and \autoref{sec:case-study} examines one matched test start in execution.

On RoboDojo Build Tower (1,050-step horizon), the frozen reference is WALL-OSS-1.0-lite; each online round collects 64 training episodes, and checkpoints are evaluated on the same 50 fixed test layouts with exploration disabled. RLInf-RLT's Actor never succeeds---0\% at every training round and test checkpoint---even though the frozen VLA itself completes 60\% of the test layouts. \arise{} not only preserves this capability after warm-up (66\% at round 0) but improves it to 68\% at round 10 and 74\% at round 15, holding 72\% at round 20.

\subsection{Ablation Study}
\label{sec:ablation}
On Letter Ensemble, we add \arise{}'s techniques one at a time to isolate their effects (\autoref{tab:t5-main}). Each policy collects 16 online episodes per round and is evaluated on the same 100 fixed test starts through round 100 (1,600 online episodes; 39,655 Critic and 19,828 Actor updates).

\begin{table}[!t]
\centering\small\setlength{\tabcolsep}{2.5pt}
\caption{Progressive ablation from RLInf-RLT to \arise{} on Letter Ensemble.}
\label{tab:t5-main}
\resizebox{\linewidth}{!}{%
\begin{tabular}{@{}lcccccc@{}}
\toprule
\textbf{Method} & \textbf{VLA} & \textbf{R0 (0 eps)} & \textbf{R35 (560 eps)} & \textbf{R75 (1,200 eps)} & \textbf{R100 (1,600 eps)} & \textbf{nAUC (R0--100)} \\
\midrule
RLInf-RLT & 28\% & 0\% & --- & --- & --- & --- \\
\quad + Critic LayerNorm & 28\% & 29\% & 52\% & 78\% & 82\% & 63.27\% \\
\quad + Split-Path Clipping & 28\% & 26\% & 56\% & 79\% & 81\% & 63.88\% \\
\quad + Residual Actor & 28\% & 29\% & 61\% & \textbf{81\%} & 83\% & 68.65\% \\
\quad + Success Anchors (\arise{}) & 28\% & \textbf{35\%} & \textbf{78\%} & 80\% & \textbf{86\%} & \textbf{70.78\%} \\
\bottomrule
\end{tabular}
}
\end{table}

Critic LayerNorm eliminates the warm-up collapse (29\% at round 0) and reaches 78\% at round 75 with 1,200 online episodes. Split-Path Clipping leaves the curve largely unchanged (63.88\% nAUC), consistent with its role as a correctness fix rather than a performance driver (\autoref{sec:preclip-bc}). The Residual Actor accelerates early learning (61\% vs.\ 52\% at round 35): it reaches nearly 80\% success in only 800 online episodes (79\% at round 50), whereas the Direct Actor requires 1,200 episodes for comparable performance (78\% at round 75), an approximately $1.5\times$ speedup in sample efficiency, and it raises the 100-round test nAUC from 63.27\% to 68.65\% (\panelref{fig:t5-actor-anchor}{a}). Success Anchors accelerate early learning further: 78\% test success at round 35 with only 560 online episodes---less than half the episodes required by RLInf-RLT + LN---compared with 61\% for a fixed VLA anchor, and a 100-round test nAUC of 70.78\% versus 68.65\% (\panelref{fig:t5-actor-anchor}{b}).

\subsection{Case Study}
\label{sec:case-study}
\begin{figure}[!t]
\centering
\includegraphics[width=0.9\linewidth]{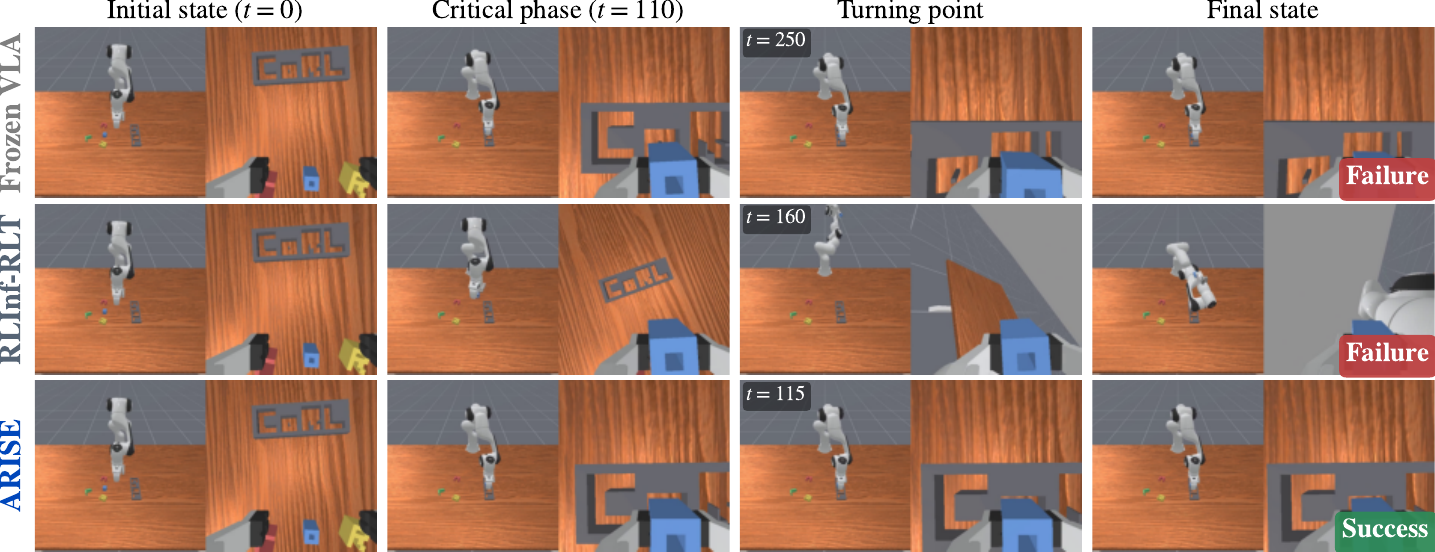}
\caption{Qualitative comparison on one matched Letter Ensemble start (letter `o'), with all three policies sharing the identical reset and frozen-VLA prefix up to the handoff at $t{=}102$. Each frame shows the head camera (left) and wrist camera (right).}
\label{fig:t5-qualitative}
\end{figure}

\autoref{fig:t5-qualitative} shows one Letter Ensemble test start (letter `o') that the frozen VLA fails and \arise{} completes. We replay the same reset for three policies: the frozen VLA runs the full episode, and RLInf-RLT and \arise{} take over at the qualified handoff ($t{=}102$). Object poses are identical across the three rollouts up to the handoff. The frozen VLA reaches the slot but presses the letter against its rim with a small alignment offset and cannot recover within 400 steps. RLInf-RLT lifts the letter away from the slot right after the handoff and drifts out of the workspace: its actor emits bound-saturated actions after warm-up (Critic hacking, \autoref{sec:critic-layernorm}). \arise{} corrects the VLA reference with bounded residual actions and completes the insertion at $t{=}119$. Videos of all three rollouts are available on the project page.

\FloatBarrier

\subsection{Real-Robot Validation}
\label{sec:real-robot}
We further compare on a real-robot USB insertion task (Dobot arm, ACP VLA), which uses a different stack from the simulation benchmarks. Our real-robot reproduction of RLT trains unstably: over 570 online episodes, its success averages 15.8\% and the smoothed rate peaks at 67.6\% before collapsing. \arise{} rises above the frozen VLA's 59.2\% within its first 100 episodes, sustains 43 consecutive successes from episode 413 to 455, and closes its last 50 episodes at 47/50 (94\%).

\section{Conclusion}
In this paper, we investigate the practical failure modes of RL Token (RLT) when adapting pretrained VLA models to precision manipulation, and propose \arise, a training recipe built on five techniques: Split-Path Clipping, Critic LayerNorm, a Residual Actor, Success Anchors, and Chunk-Level gSDE. \arise{} prevents the failures that stall RLInf-RLT---Critic hacking and failed capability inheritance---and improves beyond it: 78\% success on Letter Ensemble with only 560 online episodes, less than half the 1,200 required by RLInf-RLT + LN, and 74\% on full-episode Build Tower where RLInf-RLT's Actor never succeeds. We hope our diagnostics and training recipe offer a practical foundation for improving pretrained VLA policies with online RL.

\bibliographystyle{plainnat}
\bibliography{references}
\clearpage
\appendix
\startcontents[appendix]
\begingroup
\hypersetup{hidelinks}
\setcounter{tocdepth}{2}
\noindent{\LARGE\bfseries\color{dobotblue} Appendix Contents}\par
\vspace{0.35em}
{\color{dobotblue}\hrule}
\vspace{0.45em}
\small
\printcontents[appendix]{}{1}{}
\endgroup
\clearpage
\section{Related Work}
\label{app:related-work}

\paragraph{RL Post-Training for VLAs.}
Pretrained vision-language-action (VLA) models acquire manipulation skills through imitation learning (IL) on large-scale demonstrations~\citep{brohan2023rt2,kim2024openvla,intelligence2024pi0,intelligence2025pi05}, but remain limited by demonstration quality and coverage. RL can further improve policies through environment interaction and task rewards, learning corrective behaviors insufficiently covered by demonstrations~\citep{luo2024hilserl,lei2026rl100}. Existing VLA post-training methods follow three routes. The first fine-tunes the full VLA using offline advantage-conditioned action extraction~\citep{intelligence2025recap} or online RL~\citep{lu2025vlarl,tan2025riptvla,li2025simplevla,chen2025pirl}, at substantial computational cost and with potential disruption to pretrained representations. The second freezes the VLA backbone and adapts a consistency action head~\citep{chen2025conrft} or controls diffusion or flow generation in latent noise space~\citep{li2025grrl}, but remains tied to a specific action head or generative architecture. The third learns additive action corrections on top of a frozen VLA. Probe-Learn-Distill~\citep{xiao2025pld} distills improved residual-RL trajectories into the VLA; Foresight Residual RL~\citep{liu2026foresight} augments subtask rewards with offline foresight values; and VLaRL~\citep{saito2026vlarl} conditions simulation-trained residual control on VLA visual-language latent variables.

RLT~\citep{xu2026rlt} provides a lightweight interface for online VLA post-training by compressing final-layer VLM token representations into a readout token and training an MLP Actor-Critic on this token, robot proprioception, and a VLA reference action chunk. It has improved success and execution speed on millimeter-level real-robot tasks within several hours of interaction. Building on RLInf-RLT~\citep{yu2026rlinf}, ARISE addresses three limitations of this interface. First, predicting complete action chunks requires the lightweight MLP to both reconstruct and optimize the base policy, allowing small errors to accumulate over long horizons. The Residual Actor instead applies zero-initialized, bounded corrections to legal VLA references, preserving the pretrained capability without reference-action dropout or additional distillation. Second, VLA references may exceed the feasible action bounds, and clipping Actor outputs before computing the policy losses removes restoring gradients outside those bounds. Split-Path Clipping projects reference inputs and imitation anchors into the feasible set, evaluates Q-values on clipped actions, and computes the BC loss on pre-clipping outputs. Third, behavior regularization can constrain policy updates~\citep{nair2020awac,fujimoto2021td3bc}, but RLT's fixed VLA imitation target may penalize successful corrections discovered during autonomous online training. Success Anchors use recorded actions on executed steps of successful episodes while retaining legal VLA references on failed episodes and unexecuted terminal padding.

\paragraph{Value Learning in Offline RL.}
Offline RL learns policies from fixed datasets without collecting new transitions. In actor-critic methods, the Critic is trained primarily on dataset actions, whereas the Actor is optimized against its estimated Q-values. When the Actor proposes actions outside the dataset coverage, extrapolation errors can produce overestimated Q-values; the Actor may then favor these unsupported actions, and bootstrapped updates can propagate the errors~\citep{fujimoto2019bcq,kumar2020cql}. Existing work addresses related value estimation and optimization difficulties through critic ensembles~\citep{chen2021redq}, parameter resets that mitigate primacy bias~\citep{nikishin2022primacy}, and critic normalization~\citep{hussing2024highutd,lyle2024normalization,palenicek2025scaling}.

RLT's offline warm-up trains the Actor-Critic on existing data before online interaction begins~\citep{xu2026rlt}. In our RLInf-RLT experiments~\citep{yu2026rlinf}, we observe rapid growth in Q-values and action gradients during warm-up, alongside deteriorating Actor performance. This pattern is consistent with the Actor exploiting overestimated values in poorly covered action regions, which can overwhelm the behavior-cloning regularizer. We refer to this observed RLT failure mode as Critic hacking. ARISE introduces Critic LayerNorm to regulate critic feature scales, suppress the abnormal growth in Q-values and action gradients, and stabilize value learning.

\paragraph{Exploration in RL.}
Online RL relies on exploration to collect experience and discover improved behaviors. In continuous control, a common exploration strategy is to sample or perturb actions using Gaussian noise~\citep{fujimoto2018td3,haarnoja2018sac,haarnoja2018applications}. RLInf-RLT~\citep{yu2026rlinf}, a public implementation of RLT~\citep{xu2026rlt}, also uses independently sampled Gaussian noise during online collection. However, consecutive perturbations lack temporal correlation and can change direction abruptly, causing successive movements to counteract one another~\citep{raffin2022gsde}. Such perturbations can disrupt sustained contact and precise alignment in long-horizon manipulation, limiting the collection of successful online trajectories.

Generalized state-dependent exploration (gSDE) introduces temporal structure into exploration by applying sampled noise weights to policy features and retaining those weights over a prescribed interval~\citep{raffin2022gsde}. Within this interval, perturbations depend on the current policy features through a shared noise function, while periodic resampling changes this function over longer horizons. ARISE uses Chunk-Level gSDE, adapting this mechanism to RLT's action-chunk policy by defining noise sharing and resampling in units of action chunks. Within each chunk, the same perturbation vector is applied to all executed steps to maintain temporal consistency. A single noise matrix is reused across $n$ consecutive chunks, with each chunk's perturbation computed from this matrix and the corresponding policy features. Perturbations therefore vary with the state representation while sharing the same noise parameters. The matrix is resampled every $n$ chunks to balance temporal consistency and exploration diversity.

\section{Experimental Protocols}
\label{app:protocols}

\subsection{Tasks and action interfaces}
\paragraph{ManiSkill Side Peg Insertion.}
We use \texttt{PegInsertionSideWideClearance-v1} in ManiSkill3~\citep{tao2025maniskill3} with 8-dimensional Panda joint-delta position control, action-chunk length $C=10$, and a 500-step episode horizon. Observations consist of two RGB camera views and 9-dimensional proprioception. Episodes start from qualified handoff states sampled by the frozen reference while preserving the original elapsed step clock. The reference is a $\pi_{0.5}$-based VLA~\citep{intelligence2025pi05} trained with behavior cloning on the public \texttt{rlt-maniskill-PegInsertionSide-v1-400-succ} dataset for 5,000 steps, weighting each pre-handoff action step five times as heavily as each post-handoff step in the BC loss, reaching a 74\% qualified handoff rate. With this VLA we sample 1,920 training starts, covering 120 rounds of 16 episodes each, and 100 fixed test starts.

\paragraph{Letter Ensemble.}
On the RoboFineMani@CoRL 2026 Letter Ensemble benchmark, the policy controls the critical letter-insertion suffix from saved handoff states with action-chunk length $C=6$ and an overall 400-step episode limit. Success follows the official competition predicate (planar error $<8\text{ mm}$, symmetry-aware yaw error $<10^\circ$, object height $<3\text{ mm}$, gripper release, and rest). The frozen reference is a $\pi_{0.5}$-based VLA~\citep{intelligence2025pi05} fine-tuned to an 86.5\% qualified handoff rate, from which the handoff points that seed critical-phase training are sampled. Training draws from 301 handoff scenarios, and evaluation uses a disjoint bank of 100 fixed test handoff starts.

\paragraph{RoboDojo (WALL).}
On RoboDojo, WALL-OSS-1.0-lite predicts 32 steps and executes the first $C=16$ steps before replanning, retaining its native memory and action refiner. The Residual Actor predicts corrections over 20 normalized body-relative action coordinates, while the Critic receives the acknowledged world-frame end-effector command in a quaternion-sign-invariant representation (since re-decoding a clipped historical request through WALL's state-dependent decoder could alter the command). When a successful execution command serves as an imitation target, we invert it back to policy coordinates at the recorded decision-time pose and verify round-trip decoding, supervising only executed coordinates. Normalized gripper requests are clipped to $[0,1]$ before joint-range conversion, and Replay stores the resulting controller-level commands. On Build Tower, policies run full episodes from native reset with a 1,050-step horizon across 55 training layouts (bank 0) and 50 fixed test layouts (bank 1), after deduplicating layouts across banks.

\subsection{Representation learning and replay construction}
On ManiSkill Side Peg Insertion, the RL-Token encoder and decoder are trained for 3,000 updates (global batch 256) on the 400 official demonstrations. Initial critical-phase Replay contains 16,564 chunks: 15,575 Base chunks sampled by BC5000 and 989 Expert chunks encoded from the 400 official demonstrations. On Letter Ensemble, initial Replay contains 10,017 frozen-VLA critical-suffix chunks from the 301 training scenarios and 506 Expert critical-suffix chunks.

On RoboDojo, we train the RL-Token encoder and decoder jointly on frozen prefixes from all 100 released Build Tower demonstrations across every retained decision point (2,000 FP32 updates, global batch 256). RLInf-RLT and ARISE share the same frozen encoder and preprocessing. Because Build Tower occasionally produces prefixes longer than its 567-position table, we extend the positional table to 768 rows after training, preserving learned rows and freezing added rows at their sinusoidal initialization. For Build Tower, initial Replay combines 64 complete frozen-VLA training episodes (2,901 Base chunks, retaining both successful and failed outcomes) with a separate eight-episode successful VLA collection on training layouts disjoint from the test bank. Minibatches sample decision chunks uniformly.

\subsection{Baselines and training budgets}
Across tasks, RLInf-RLT uses the Direct Actor with its configured reference dropout ($p=0.5$) during Actor updates, while retaining the complete VLA reference during environment interaction and test evaluation. ARISE uses the Residual Actor (without reference dropout), Split-Path Clipping, Critic LayerNorm, and Success Anchors: the imitation target is the recorded action on successful episodes and the legal VLA reference otherwise (\autoref{sec:success-anchors}). Controls with a fixed VLA anchor instead use $\operatorname{clip}_{\mathcal A}(\tilde a)$ on all samples.

Offline warm-up performs 30,000 Critic and 15,000 Actor updates (2:1 update ratio, Adam learning rate $10^{-4}$, target Polyak coefficient $0.005$, global batch 512, microbatch 128). Test evaluations disable exploration noise:
\begin{itemize}
  \item \textbf{ManiSkill Side Peg Insertion:} 16 training episodes per round for 120 rounds (1,920 episodes), evaluated every five rounds on the same 100 fixed test starts.
  \item \textbf{Letter Ensemble:} 16 training episodes per round for 100 rounds (1,600 episodes; 39,655 Critic and 19,828 Actor updates), evaluated every five rounds on the same 100 fixed test starts (rounds 0--100).
  \item \textbf{RoboDojo Build Tower:} 64 training episodes and 400 Critic / 200 Actor updates per round (global batch 512) for 20 rounds, using chunk-level gSDE with the noise matrix shared across $n=2$ chunks ($\sigma_{\mathrm{matrix}}=0.1$), evaluated every five rounds on the same 50 fixed test layouts (rounds 0--20).
\end{itemize}
We report checkpoint test success rates and compute normalized area under the curve (nAUC) via trapezoidal integration over checkpoints evaluated in all compared arms.

\subsection{Split-Path Clipping diagnostics}
\label{app:split-path-protocol}
Both Peg Direct Actors use two 256-wide hidden layers, without Residual Actor parameterization or Critic LayerNorm. Both use the BC5000 reference and the same 16,564 Replay chunks (15,575 Base and 989 Expert), with identical initial Actor, Critic, and target parameters and RNG states. Each model completes 30,000 Critic and 15,000 Actor warm-up updates with the original 512/128 batch configuration, reference dropout, TD3 noise, and Q/BC schedule. Post-warm-up diagnostics use the same recorded observations without action noise or reference dropout. Coordinate violations are counted before execution clipping. BC MSE uses the legal VLA target $\operatorname{clip}_{\mathcal A}(\tilde a)$ and averages squared pre-clipping errors over all $10\times8$ coordinates in each Replay chunk. Test success is measured on the same 100 critical-phase physical starting states with Actor exploration disabled.

\subsection{Paired LayerNorm warm-up}
\label{app:ln-protocol}

\paragraph{Data, initialization, and optimization.}
Both arms in \autoref{sec:critic-layernorm} reuse the same 10,017 frozen-VLA training transitions and 506 Expert transitions from the Letter Ensemble critical suffix ($C=6$, episode limit 400). LayerNorm parameters in the two Critic heads are the only additional trainable parameters. The diagnostic control RLInf-RLT ($w_Q=0$) retains the unnormalized Critic, identical initialization, and the same transitions while setting $w_Q=0$ in the Actor objective throughout warm-up. Both arms run 30,000 Critic and 15,000 Actor updates with Adam learning rates $10^{-4}$, global batch 512, microbatch 128, per-step $\gamma=0.99$, bootstrap discount $\gamma^6$, target coefficient $0.005$, and the native Q/BC weight schedule and gradient clipping.

\paragraph{Measurements.}
We log Critic loss, gradient norms, Q values, TD targets, and TD errors at every update, retain checkpoints every 1,000 updates, and evaluate a fixed first-training microbatch every 100 updates. Because TD targets evolve with the target networks, this batch MSE reflects moving bootstrap targets rather than a fixed-label validation error. In \panelref{fig:critic-layernorm-diagnostics}{a}, mean Q averages both Critic heads on this fixed batch, and the post-warm-up task success rates in \panelref{fig:critic-layernorm-diagnostics}{b} come from the corresponding closed-loop policy evaluations.

\end{document}